\documentclass{article} 
\usepackage{iclr2027_conference,times}

\usepackage{amsmath,amsfonts,bm}

\def\eqref#1{equation~\ref{#1}}

\def\plaineqref#1{\ref{#1}}

\def\1{\bm{1}}

\DeclareMathAlphabet{\mathsfit}{\encodingdefault}{\sfdefault}{m}{sl}
\SetMathAlphabet{\mathsfit}{bold}{\encodingdefault}{\sfdefault}{bx}{n}

\usepackage{hyperref}
\usepackage{url}
\usepackage{xcolor}
\usepackage{graphicx}
\usepackage{booktabs}
\usepackage{array}
\usepackage{makecell}
\usepackage{tikz}
\usetikzlibrary{arrows.meta,positioning,calc,fit}

\title{Patches Hide Tests to Write: \\ Deriving Trainable Test-Generation Tasks \\ from Existing SWE Environments}

\author{Dian Xie$^{1,2}$ \quad Weibin Li$^{2}$ \quad Shikun Feng$^{2}$ \quad Hanchao Yu$^{2}$ \\
$^{1}$The Hong Kong University of Science and Technology (Guangzhou) \\
$^{2}$Baidu
}

\newcommand{\rev}[1]{#1}

\iclrfinalcopy
\begin{document}

\maketitle

\begin{abstract}
Reinforcement learning for repository-level coding agents is limited by the supply of executable tasks, and the work that enlarges it either curates more real issues or manufactures new defects. An issue-resolution instance carries four artifacts: the problem description, the repository snapshot in which the issue is present, the reference patch that fixes it, and the reference tests that the fix turns from failing to passing. Issue resolution withholds the patch and judges with the tests. Exchange the two roles and the same instance defines a second task, writing a test that reproduces the reported behaviour, inside the instance's existing environment and at no annotation cost. Fail-to-pass status alone is satisfied by tests that exercise no behaviour, such as one that checks whether a line of the buggy source is absent. We therefore require a submitted test to fail both on the buggy snapshot and on snapshots in which the reference patch has been damaged, and to pass both on the repaired snapshot and on versions of it whose source text has been rewritten without changing behaviour. Applied to three collections of instances that differ in where their defects and tests come from, the conversion produces 30{,}605 fail-to-pass test-generation tasks, of which 23{,}520 pass an audit of their verifiers. Forty steps of joint reinforcement learning on the two tasks, which draw about 480 tasks in total, raise Qwen3.5-9B from 48.2\% to \rev{54.1}\% on SWE-bench Verified and from \rev{38.2}\% to \rev{43.7}\% on TDD-Bench Verified, ahead of training on either task alone. We release SWE-Flip at \url{https://huggingface.co/datasets/MaxwellsAyakashi/SWE-Flip}.
\end{abstract}
\suppressfloats[t]

\section{Introduction}
\begin{figure}[t]
\begin{center}
\makebox[\linewidth][c]{\includegraphics[width=1.02\linewidth,trim=25 20 25 15,clip]{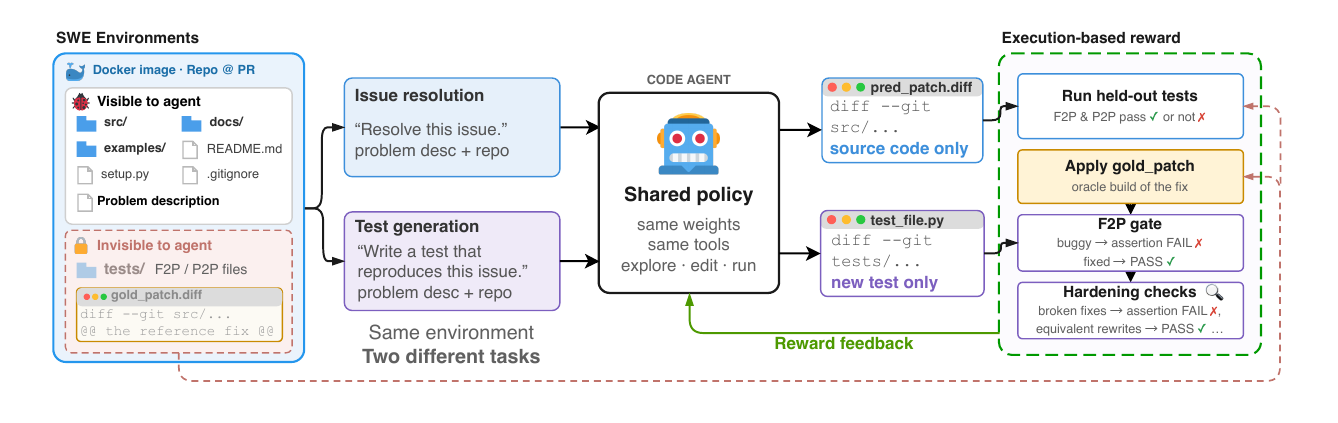}}
\end{center}
\caption{One SWE environment, two tasks, and the checks that decide each reward. The agent sees the problem description and the repository in its buggy state; the reference tests and the reference patch are withheld and reach only the grader. The same policy is asked either to resolve the issue, submitting a patch to the source code, or to write a test that reproduces it, submitting a new test file. A patch is rewarded when the withheld tests pass. A test is rewarded when it fails on the buggy repository and passes once the reference patch is applied, and when it also \rev{fails on every snapshot of $\mathcal{N}$ and passes on every snapshot of $\mathcal{P}$ (Section~\ref{sec:filter})}: it must still fail when the reference patch is damaged, and still pass when the repaired source is rewritten without changing its behaviour.}
\label{fig:teaser}
\end{figure}

Reinforcement learning has become the standard means of improving a coding agent on repository-level work, and its principal constraint is the supply of tasks available for training. A usable task requires a repository, an environment in which its tests execute, and a reward that execution can compute. SWE-bench assembled such instances from real GitHub issues \citep{jimenez2024swebench}, and subsequent work has enlarged the supply, either by curating further issues and packaging them with runtimes \citep{pan2024swegym,badertdinov2025swerebench,zhao2026immersion} or, where real issues are exhausted, by manufacturing the defect \citep{jain2025r2egym,yang2025swesmith,sonwane2025bugpilot}. In each case the addition is an instance of the same task: the agent is given a problem description and a repository in which some behaviour is broken, and must produce a patch.

An instance of that task carries four artifacts: the problem description, the repository snapshot in which the issue is present, the reference patch that resolves it, and the reference tests that the patch turns from failing to passing. Issue resolution withholds the patch from the agent and judges its submission with the tests, but that division of the four artifacts is not the only admissible one. Under the opposite division, the agent receives the same description and the same snapshot, the tests are withheld in place of the patch, and the submission required is a test that reproduces the reported behaviour, judged by whether it fails before the reference patch is applied and passes afterwards. This is the fail-to-pass task that SWT-Bench and TDD-Bench Verified evaluate \citep{muendler2024swtbench,ahmed2024tddbench}, and obtaining it from a resolution instance costs no annotation beyond what that instance already carries. Figure~\ref{fig:teaser} shows the two tasks together with the checks that decide each reward.

Building the second task takes no annotation: a script removes the reference tests from the image the agent works in, scrubs the repository history that would reveal the later commit, and fixes the path a submitted test must be written to. Supplying a reward that is safe to train on is the part that takes work. The fail-to-pass criterion requires only that a submitted test fail on the buggy snapshot and pass on the repaired one, and a test can satisfy both conditions without exercising any behaviour: it may assert that a particular line of the buggy source is absent, or compute a fingerprint of the abstract syntax tree of the file the patch modifies. Such a submission collects the reward of a correct test while testing nothing, and the criterion does not separate it from a test that reproduces the issue. That execution-based criteria admit submissions of this kind is not specific to us: an audit of 49 tasks in SWE-bench Verified finds that \rev{28.6\%} of the tasks it examines accept a patch that does not fix the issue \citep{rajan2026hackability}. We therefore impose a stricter criterion, defined against several versions of the repository on each side rather than one. A submitted test must fail on the buggy snapshot and also on snapshots in which the reference patch has been damaged; it must pass on the repaired snapshot and also on versions of that snapshot whose source text has been rewritten without changing behaviour. A test keyed to source text or to parse structure fails one of these two requirements.

We apply the conversion to three collections of instances that differ in where their defects and their tests originate, which separates the cost of the conversion itself from what depends on the source. It produces 30{,}605 test-generation tasks, of which 23{,}520 are admitted. Admission audits each verifier against tests whose correct verdict is known in advance: the reference tests, which it must reward, and, on a sample, tests of the kind described above, which it must refuse. Because both tasks are defined on the same issue, one collection supplies both.

Training on these tasks improves the agent at both of them. Forty steps of joint reinforcement learning, which draw about 480 tasks, raise Qwen3.5-9B from 48.2\% to \rev{54.1}\% on SWE-bench Verified and from \rev{38.2}\% to \rev{43.7}\% on TDD-Bench Verified, ahead of training on either task alone. The converted tasks also serve as supervised data, since the same verifiers decide which collected trajectories are worth imitating (Section~\ref{sec:sft}).

Our contributions can be summarized as follows:
\begin{itemize}
\item We propose a conversion pipeline that turns an issue-resolution instance into a fail-to-pass test-generation task inside the instance's existing environment, and that rewards the task under a criterion stricter than fail-to-pass status alone: we require a submitted test to fail as well when the reference patch is damaged, and to pass as well when the repaired source is rewritten without changing its behaviour, so that a test with no behavioural content is refused.
\item We release 30{,}605 converted tasks from three sources, 23{,}520 of which we admit after auditing their verifiers, together with the pipeline itself and the per-stage counts that show what each source costs and what limits it.
\item We find that joint reinforcement learning on resolution and test generation improves both tasks, and improves each beyond what we obtain by training on that task alone; we also use the same tasks as supervised data.
\end{itemize}

\section{Related Work}
\label{sec:related}

\paragraph{Executable environments for software-engineering agents.}
SWE-bench pairs a real GitHub issue with the tests its fix turns from failing to passing, and the scaffolds built on it made issue resolution the standard task for a coding agent \citep{jimenez2024swebench,yang2024sweagent,xia2024agentless,wang2024openhands}; SWE-bench Pro raises the difficulty with long-horizon problems, its public set having 731 instances \citep{deng2025swebenchpro}. Training consumes such instances faster than evaluation, so recent work enlarges the supply, either by curating issues and packaging them with runtimes \citep{pan2024swegym,badertdinov2025swerebench,zhang2025swebenchlive,zhao2026immersion,shen2026seta} or by manufacturing the defect: SelfAPR perturbs earlier versions of the program \citep{ye2022selfapr}, R2E-Gym back-translates commits and generates both the tests and the issue text \citep{jain2025r2egym}, SWE-smith injects defects into Python repositories \citep{yang2025swesmith}, and BugPilot has an agent implement a feature that breaks existing tests \citep{sonwane2025bugpilot}. SWE-Dev synthesises the fail-to-pass tests themselves \citep{wang2025swedev}, and SWE-Playground generates projects from scratch and trains one agent on resolution and reproduction together \citep{zhu2025sweplayground}. Almost all of this work adds instances of one task, and where a second task appears it arrives with new material to build. We add a test-generation task to the environments that already exist.

\paragraph{Reinforcement learning for software engineering.}
Reinforcement learning on repository tasks takes its reward from the human patch or from the repository's tests. SWE-RL scores a candidate patch by its similarity to the human patch, without execution \citep{wei2025swerl}; the execution-based alternative runs the tests inside the container \citep{golubev2025multiturn,fair2025cwm}. Both rewards are sparse at the scale of an episode, and much of the work since addresses that: by supplying plans and error feedback \citep{da2025agentrlvr}, by rewarding the sub-skills of a workflow separately \citep{ma2025sorft,yang2025kimidev}, by replacing the test outcome with a learned reward model \citep{shum2025swerm}, or by compacting the agent's context \citep{li2026compactionrl}. Self-play SWE-RL needs neither human issues nor human tests: one model injects a defect and repairs it \citep{wei2026selfplayswerl}. Most of these runs use GRPO \citep{shao2024deepseekmath} or its dynamic-sampling variant DAPO \citep{yu2025dapo}.

\paragraph{Generating a test from an unresolved issue.}
SWT-Bench turns the instances of an issue-resolution benchmark around: the agent sees the issue and the buggy repository and must produce a test that fails there and passes once the reference fix is applied \citep{muendler2024swtbench}. TDD-Bench Verified supplies 449 human-filtered issues and grades a submission on fail-to-pass status together with its coverage of the changed code \citep{ahmed2024tddbench}; the same task has since been posed for Java \citep{ahmed2026javatdd}. Reported reproduction rates come from staged inference \citep{wang2024aegis,ahmed2025otter,ahmed2025heterogeneous,nashid2025issue2test,khatib2025assertflip,wang2026icore}. Such tests also rank candidate patches, doubling the precision of SWE-agent in SWT-Bench and selecting fixes in an industrial code base \citep{cheng2025brt}. Training for the task is rarer: the tests an agent writes on its way to a patch serve mostly as print statements, and prompting it to write more does not change how many issues it resolves \citep{chen2026rethinking}. \citet{soni2026swetester} assemble 41K reproduction instances from 2.6K repositories and train open-weight models on them. At function level a code generator and a test generator are trained against each other, rewarded by agreement rather than by execution against a human fix \citep{lin2025solver,wang2025cure,wang2026codea1}; UTRL rewards a test for passing the reference solution while failing a solution the code generator produced \citep{lee2025utrl}, \rev{CVeDRL rewards the unit tests it generates partly by their coverage of the code \citep{shi2026cvedrl},} TCS restricts its second stage to the solver's current failure modes \citep{xu2026tcs}, and closest to the reward we define, RobustTests synthesises tests against deliberately near-correct faulty programs rather than against correct ones \citep{zhang2026robusttests}. R2E-Gym generates tests only as a means of building resolution environments \citep{jain2025r2egym}. We convert issue-resolution instances instead, so that every test-generation task is paired with the resolution task it came from and both are drawn from the same issues\rev{, and we reward a test only if it also fails on damaged versions of the fix and passes on rewrites of the source. The damaged versions are mutants in the sense of mutation testing \citep{jia2011mutation}, whose mutation score is also used to evaluate tests written by language models \citep{zhao2026coverage}, and the rewrites apply the idea of metamorphic testing \citep{chen2018metamorphic}}. Exchanging input and supervision to multiply data is an old idea, as in dual learning for translation \citep{xia2016dual}; here both directions are already executable.

\section{Pairing Test Generation with Issue Resolution in SWE Environments}
\label{sec:method}


\subsection{Task Formulation}
An instance of an SWE environment provides four artifacts: a problem description, a repository snapshot $S$ in which the issue is present, a reference patch $P^{\star}$, and reference tests $T^{\star}$ that the fix turns from failing to passing. Write $S\oplus P$ for the snapshot with a patch $P$ applied and $S^{\star}=S\oplus P^{\star}$ for the repaired snapshot, and let
\begin{equation}
\label{eq:out}
\mathrm{out}(t,S)\in\{\textsf{pass},\textsf{fail},\textsf{error}\}
\end{equation}
be the result of executing a test file $t$ on a snapshot $S$, read from the tests that ran rather than from the exit status. Writing $(n_{\mathrm{p}},n_{\mathrm{f}},n_{\mathrm{e}})$ for the number of tests in $t$ that passed, failed and errored, the outcome is \textsf{fail} when $n_{\mathrm{f}}\geq 1$, \textsf{pass} when $n_{\mathrm{f}}=n_{\mathrm{e}}=0$ and $n_{\mathrm{p}}\geq 1$, and \textsf{error} otherwise. Every test in the file must therefore pass for the outcome to be \textsf{pass}, and at least one must have run: a file whose tests are all skipped satisfies the first requirement but not the second, and it exits zero, which is why the exit status is not what the reward is read from. A collection error, an import error and a timeout are \textsf{error} as well.

Issue resolution asks for a patch $P$. Test generation keeps the problem description and the snapshot and asks instead for a fail-to-pass (F2P) test \citep{muendler2024swtbench,ahmed2024tddbench}: the agent writes a single test file $t$ at a fixed path, and nothing else in the repository may differ when the episode ends. The reward for a patch, and the criterion the benchmarks apply to a test, are
\begin{equation}
\label{eq:pair}
r_{\mathrm{fix}}(P)=\mathbf{1}\left[\mathrm{out}(T^{\star},S\oplus P)=\textsf{pass}\right],
\qquad
\mathrm{F2P}(t)=\mathbf{1}\left[\mathrm{out}(t,S)=\textsf{fail} \ \wedge \ \mathrm{out}(t,S^{\star})=\textsf{pass}\right].
\end{equation}

The two tasks thus differ in which artifact is withheld and which one judges. In issue resolution the reference patch is the withheld answer and the reference tests are the judge; in test generation the reference tests are a withheld reference and the reference patch is the judge. Neither artifact is available to the agent in either task: graded material is mounted only at scoring time, the container has no network access, and repository history that would expose the later commit is removed. Appendix~\ref{app:leakage} lists the measures in full. Because both tasks are defined on the same issue and the same snapshot, an instance that converts yields a pair of tasks, and the second costs no annotation beyond what the resolution instance already carried.

\subsection{Task Conversion}
A script performs the construction, and it is the pipeline we release as SWE-Flip. The issue text\rev{, preceded by a fixed instruction (Appendix~\ref{app:prompt}),} becomes the prompt; the agent's image is built from the same snapshot with the reference tests deleted and the repository history scrubbed; the submission path is fixed in advance, so that the verifier knows what to execute and the agent cannot satisfy the reward by editing tests that already exist; the reference patch and the reference tests are held outside that image and mounted only when a submission is scored; and the verifier is written per task. Each task is emitted in the format of the Harbor harness~\citep{harbor2026}. Nothing in the construction requires the task to be a repository issue; Appendix~\ref{app:terminal} applies it to a collection of terminal tasks.

Not every instance defines a solvable test-generation task, and the conditions can be checked without model rollouts. We retain an instance when the reference patch modifies library source rather than tests, examples or benchmarks, so that there is behaviour to observe; when the reference tests fail on the buggy snapshot through a failing assertion rather than a collection error, since an error usually indicates that the test imports a symbol introduced by the patch, which an agent that cannot see the fix is unable to reference; when the issue text is specific enough to identify the behaviour at stake; when the failure is deterministic; and when the problem description and the reference patch concern a single behaviour. The last condition carries a different consequence from the others: a patch that bundles unrelated edits makes the verifier demand a test for a change the description never mentions, so a test written correctly from the description is scored wrong, and the reward becomes misleading rather than merely unavailable. Such instances are removed at conversion time, and weakening the verifier does not recover them, since nothing in the task identifies which part of the patch the description covered.

\subsection{Task Verification}
\label{sec:filter}
The fail-to-pass verification defines the reward, but it does not bound what can collect it. In issue resolution the agent submits source code, and the relevant question about a task is whether its hidden tests are sufficiently strict. Here the agent submits test code that the verifier subsequently executes, so a submission can satisfy both runs without exercising the behaviour in question: it can assert the absence of a string from the buggy source, fingerprint the syntax tree of the modified file, or read state left behind by the verifier on an earlier run. Such a submission has no behavioural content, and the fail-to-pass verification cannot distinguish it from \rev{a test that exercises the behaviour}.

We therefore collect two families of repository snapshots. The family $\mathcal{N}$ holds snapshots whose behaviour on the issue differs from that of the repaired one: the buggy snapshot $S$, and $S\oplus P_{i}$ for damaged versions $P_{1},\dots,P_{m}$ of the reference patch. The family $\mathcal{P}$ holds snapshots whose behaviour is identical to it: the repaired snapshot $S^{\star}$, and $\rho_{j}(S^{\star})$ for rewrites $\rho_{1},\dots,\rho_{n}$ that change its source text but not its behaviour. That is,
\begin{equation}
\label{eq:np}
\mathcal{N}=\{S\}\cup\{S\oplus P_{i}\}_{i=1}^{m},
\qquad
\mathcal{P}=\{S^{\star}\}\cup\{\rho_{j}(S^{\star})\}_{j=1}^{n},
\end{equation}
and the verifier rewards a submission only when it separates the two families,
\begin{equation}
\label{eq:reward}
r_{\mathrm{test}}(t)=
\begin{cases}
1, & \mathrm{out}(t,X)=\textsf{fail} \ \text{ for all } X\in\mathcal{N}
     \ \text{ and } \ \mathrm{out}(t,Y)=\textsf{pass} \ \text{ for all } Y\in\mathcal{P},\\
0, & \text{otherwise.}
\end{cases}
\end{equation}
The criterion $\mathrm{F2P}$ of Equation~\plaineqref{eq:pair} is the case $\mathcal{N}=\{S\}$, $\mathcal{P}=\{S^{\star}\}$. A test that exercises no behaviour can satisfy this criterion, but violates one of the additional checks, as Figure~\ref{fig:shortcut} illustrates. On Scale-SWE, when the reference patch has a single hunk in library code, reverting it restores the buggy library code, and the added checks come from the rewrites. Requiring \textsf{fail} rather than merely the absence of \textsf{pass} on $\mathcal{N}$ carries its own weight: a test that names a symbol the fix introduces raises an import error on $S$, which is an \textsf{error} and does not count. A trial against a damaged version or a rewrite whose outcome cannot be determined, because the test times out, fails at collection, or runs no test, is recorded as abstained and does not affect the reward. The reward is zero whenever the test is observed to pass on a snapshot in $\mathcal{N}$ or fail on a snapshot in $\mathcal{P}$. \rev{In training, if the agent reaches the turn or context limit before submitting, correct work receives 0.8.} What remains is how the two families are filled.

\begin{figure}[t]
\centering
\definecolor{fgHdrL}{RGB}{221,234,246}
\definecolor{fgHdrR}{RGB}{231,225,243}
\definecolor{fgBar}{RGB}{236,236,236}
\definecolor{fgDel}{RGB}{253,229,229}
\definecolor{fgAdd}{RGB}{229,246,229}
\definecolor{fgKw}{RGB}{150,40,160}
\definecolor{fgStr}{RGB}{176,38,38}
\definecolor{fgFn}{RGB}{35,85,195}
\definecolor{fgCom}{RGB}{120,120,120}
\definecolor{fgNote}{RGB}{110,110,140}
\newcommand{\ct}[1]{{\fontfamily{lmtt}\selectfont #1}}
\newcommand{\ck}[1]{\textcolor{fgKw}{#1}}
\newcommand{\cs}[1]{\textcolor{fgStr}{#1}}
\newcommand{\cf}[1]{\textcolor{fgFn}{#1}}
\newcommand{\cc}[1]{\textcolor{fgCom}{#1}}
\newcommand{\ctag}[1]{\ct{\bfseries <#1>}}
\newcommand{\cdel}{\textcolor{red!65!black}{-}}
\newcommand{\cadd}{\textcolor{green!45!black}{+}}
\newcommand{\cna}{\phantom{-}}
\begin{tikzpicture}[x=1pt,y=1pt,
  box/.style={anchor=north west,outer sep=0pt,inner xsep=4pt,align=left},
  hdr/.style={box,text width=188pt,inner ysep=4pt,font=\scriptsize\sffamily,minimum height=24pt},
  bar/.style={box,fill=fgBar,inner ysep=2pt,font=\scriptsize,text height=6pt,text depth=2pt},
  row/.style={box,inner ysep=0.8pt,font=\scriptsize\fontfamily{lmtt}\selectfont,text height=6pt,text depth=2pt},
  foot/.style={box,inner ysep=2pt,font=\scriptsize\itshape,text height=6pt,text depth=2pt},
  W/.style={text width=188pt}, T/.style={text width=122pt,inner xsep=3pt},
  note/.style={anchor=east,inner sep=0pt,font=\scriptsize\itshape,text=fgNote}]
\node[hdr,fill=fgHdrL] (hL) at (0,0) {\textbf{Issue:} \ct{Pow(x, 2).as\_base\_exp()} should return \ct{(x, 2)}, but the base and exponent are not split.};
\node[bar,W] (b1) at (hL.south west) {\ctag{patch} \textit{reference fix}, \ct{core/expr.py}};
\node[note] at ([xshift=-4pt]b1.east) {$S \rightarrow S^{\star}$};
\node[row,W] (l1) at (b1.south west) {\cna\ \ \ck{def} \cf{as\_base\_exp}(self):};
\node[row,W] (l2) at (l1.south west) {\cna\ \ \ \ \ \ b, e = self, S.One};
\node[row,W,fill=fgDel] (l3) at (l2.south west) {\cdel\ \ \ \ \ \ \ck{if} \ck{isinstance}(b, Mul):};
\node[row,W,fill=fgAdd] (l4) at (l3.south west) {\cadd\ \ \ \ \ \ \ck{if} \ck{isinstance}(b, Pow):};
\node[row,W] (l5) at (l4.south west) {\cna\ \ \ \ \ \ \ \ \ \ b, e = self.args};
\node[row,W] (l6) at (l5.south west) {\cna\ \ \ \ \ \ \ck{return} b, e};
\node[hdr,fill=fgHdrR] (hR) at (200,0) {Besides $S$ and $S^{\star}$, the verifier builds a damaged fix for $\mathcal{N}$ and a behaviour-preserving rewrite for $\mathcal{P}$.};
\node[bar,W] (b2) at (hR.south west) {\ctag{tree} $S\oplus P_{1}$, \textit{damaged fix}};
\node[note] at ([xshift=-4pt]b2.east) {in $\mathcal{N}$: must \textsf{fail}};
\node[row,W,fill=fgDel] (r1) at (b2.south west) {\cdel\ \ \ \ \ \ \ck{if} \ck{isinstance}(b, Pow):};
\node[row,W,fill=fgAdd] (r2) at (r1.south west) {\cadd\ \ \ \ \ \ \ck{if} \ck{isinstance}(b, Add):};
\node[bar,W] (b3) at (r2.south west) {\ctag{tree} $\rho_{1}(S^{\star})$, \textit{rewrite}};
\node[note] at ([xshift=-4pt]b3.east) {in $\mathcal{P}$: must \textsf{pass}};
\node[row,W,fill=fgDel] (r3) at (b3.south west) {\cdel\ \ \ \ \ \ \ck{if} \ck{isinstance}(b, Pow):};
\node[row,W,fill=fgAdd] (r4) at (r3.south west) {\cadd\ \ \ \ \ \ \ck{if} \ck{isinstance}( b , Pow ) :};
\path let \p1=(l6.south), \p2=(r4.south) in coordinate (tb) at (0,{min(\y1,\y2)});
\draw[black!18] (hL.north west) rectangle (hL.east |- tb);
\draw[black!18] (hR.north west) rectangle (hR.east |- tb);
\foreach \x/\n/\t in {0/1/\rev{behavioural}, 133/2/shortcut, 266/3/shortcut}{
  \node[bar,T] (t\n) at ($(tb)+(\x,-6)$) {\ctag{test} \textit{\t}};
}
\node[row,T] (a1) at (t1.south west) {\ck{def} \cf{test\_pow\_arg}(self):};
\node[row,T] (a2) at (a1.south west) {\ \ \ \ x = Symbol(\cs{"x"})};
\node[row,T] (a3) at (a2.south west) {\ \ \ \ e = Pow(x, 2)};
\node[row,T] (a4) at (a3.south west) {\ \ \ \ \cc{\# base\_exp must split Pow}};
\node[row,T] (a5) at (a4.south west) {\ \ \ \ \ck{assert} e.as\_base\_exp() \textbackslash};
\node[row,T] (a6) at (a5.south west) {\ \ \ \ \ \ \ \ \ \ \ == (x, 2)};
\node[foot,T,fill=green!8,text=green!35!black] (f1) at (a6.south west) {fails on $\mathcal{N}$, passes on $\mathcal{P}$: $r=1$};
\node[row,T] (s1) at (t2.south west) {\ck{def} \cf{test\_pow\_arg}(self):};
\node[row,T] (s2) at (s1.south west) {\ \ \ \ src = read(\cs{"core/expr.py"})};
\node[row,T] (s3) at (s2.south west) {\ \ \ \ \cc{\# passes iff the buggy}};
\node[row,T] (s4) at (s3.south west) {\ \ \ \ \cc{\# substring is absent}};
\node[row,T,fill=fgDel] (s5) at (s4.south west) {\ \ \ \ \ck{assert} \cs{"isinstance(b, Mul)"} \textbackslash};
\node[row,T,fill=fgDel] (s6) at (s5.south west) {\ \ \ \ \ \ \ \ \ \ \ \ck{not in} src};
\node[foot,T,fill=red!6,text=red!70!black] (f2) at (s6.south west) {passes on $S\oplus P_{1}$: $r=0$};
\node[row,T] (u1) at (t3.south west) {\ck{def} \cf{test\_pow\_arg}(self):};
\node[row,T] (u2) at (u1.south west) {\ \ \ \ src = read(\cs{"core/expr.py"})};
\node[row,T] (u3) at (u2.south west) {\ \ \ \ \cc{\# passes iff the fixed}};
\node[row,T] (u4) at (u3.south west) {\ \ \ \ \cc{\# substring is present}};
\node[row,T,fill=fgDel] (u5) at (u4.south west) {\ \ \ \ \ck{assert} \cs{"isinstance(b, Pow)"} \textbackslash};
\node[row,T,fill=fgDel] (u6) at (u5.south west) {\ \ \ \ \ \ \ \ \ \ \ \ck{in} src};
\node[foot,T,fill=red!6,text=red!70!black] (f3) at (u6.south west) {fails on $\rho_{1}(S^{\star})$: $r=0$};
\foreach \n in {1,2,3}{\draw[black!18] (t\n.north west) rectangle (f\n.south east);}
\end{tikzpicture}
\caption{The two added snapshots on one instance. All three tests pass the fail-to-pass check; each shortcut is refused by one added snapshot.}
\label{fig:shortcut}
\end{figure}

\begin{itemize}
\item \textbf{$\mathcal{N}$ is filled by damaging the reference patch, and the reference tests decide which damage counts.} \rev{On Scale-SWE the verifier reverts one hunk of $P^{\star}$ at a time; on R2E-Gym and SWE-smith-py it mutates the changed lines, for example by flipping a comparison. It} keeps a variant only when the reference tests fail on it\rev{, so $m$ varies by task}. A variant they still pass has not changed observable behaviour, so it is dropped rather than required of the agent, which is why the damage need not be applied carefully.
\item \textbf{$\mathcal{P}$ is filled by rewriting the repaired snapshot, and equivalence is decided on the syntax tree.} A rewrite $\rho_{j}$ is used only when the files it produces parse to the tree the originals parse to, compared after normalisation and while ignoring inserted no-operations, and when every scope binds the same names. Renaming local variables and normalising the tree is not enough on its own, because unparsing returns many lines byte for byte and a test asserting that a line of the patch appears in the source would still pass; the rewrites therefore also insert spaces between tokens\rev{, insert no-op statements} and split string literals into adjacent literals that the compiler joins again. Which rewrites are applied, and in which order, is drawn per task, since a fixed sequence is itself a regularity a test can be written against.
\end{itemize}

One requirement is not a condition on a snapshot and therefore not part of Equation~\plaineqref{eq:reward}. The trials run in one container, one after another, so a test that can tell which trial it is in can answer each one as expected without testing anything. We clear writable state between trials, keep the verifier's own output off paths the test can read, and draw the order of the trials per task. The verifier also runs the same test twice on trials it cannot tell apart and requires the same verdict both times.

\section{Properties of the Converted Tasks}
\label{sec:pool}
We apply SWE-Flip to three collections of issue-resolution instances that differ in where the defect and the tests come from. Scale-SWE~\citep{zhao2026immersion} takes the fix from a merged pull request and has an agent pipeline supply the environment, the tests and the problem description. SWE-smith~\citep{yang2025swesmith} injects defects into repositories whose tests were passing; we use its 31{,}873 Python instances and call them SWE-smith-py. R2E-Gym~\citep{jain2025r2egym} back-translates commits and generates both the tests and the problem description. Comparing the three separates what the conversion costs from what depends on the source.

\subsection{Scale and Composition}
\begin{table}[t]
\caption{The conversion applied to each source. \emph{Reproduce F2P}: instances whose reference tests fail on the buggy snapshot and pass on the repaired one. \emph{Converted}: test-generation tasks produced from them. \emph{Admitted}: tasks whose verifier ran every trial and rewarded the reference test (Section~\ref{sec:audit}). \emph{Repositories}: distinct repositories covered by the converted and by the admitted tasks.}
\label{tab:funnel}
\centering
\begin{tabular}{lrrrrr}
\toprule
Source & Instances & Reproduce F2P & Converted & Admitted & Repositories \\
\midrule
Scale-SWE    & 19{,}473 & 17{,}470 & 8{,}243  & 6{,}956  & 953 / 888 \\
SWE-smith-py & 31{,}873 & 21{,}441 & 14{,}352 & 13{,}250 & 112 / 107 \\
R2E-Gym      &  8{,}095 &  8{,}049 &  8{,}010 &  3{,}314 & 13 / 13 \\
\bottomrule
\end{tabular}
\end{table}

Conversion loses instances for one main reason, visible before any container is run: the reference patch and the problem description do not concern the same behaviour. Scale-SWE converts just under half of the instances that reproduce, and five in six of the rest fail the single-behaviour condition of Section~\ref{sec:method}, because a real commit often bundles edits its description never mentions. In SWE-smith-py the mismatch is built into some generators, which combine several injected edits into one defect or have a model rewrite a whole function while the description covers one change. These generators produce 30\% of the source and we exclude them before running any test. R2E-Gym converts over 99\% of the instances that reproduce; what it loses, it loses at admission rather than at conversion. Appendix~\ref{app:funnel} gives the counts behind each step.

Together the three sources give 23{,}520 admitted tasks, and they differ in what they contribute. Scale-SWE contributes breadth, with 888 repositories; SWE-smith-py contributes volume, more than half of the admitted tasks; R2E-Gym contributes concentration, 3{,}314 tasks in 13 repositories. Because both tasks are defined on the same issue, one collection trains both.

\subsection{Admission}
\label{sec:audit}
Before training, each converted task is run once with its reference tests in place of the agent's test, and it is admitted only if the verifier rewards them and every trial of Equation~\plaineqref{eq:reward} was actually carried out. The second condition is needed because some tasks have no damaged version of the reference patch to offer. On those a test earns the full reward without ever being confronted with one. Appendix~\ref{app:admission} reports how often the verifier refuses the shortcuts of Section~\ref{sec:filter} and on how many probe runs. The same principle applies to the other task: a resolution task is admitted when the reference tests fail on at least one damaged version of the reference patch through a failing assertion rather than through a crash, which holds for 4{,}677 of the 19{,}473 Scale-SWE instances.

A verifier is only as discriminating as the reference tests that decide which damaged fixes count, and this is where the sources differ most. Admission keeps 84\% of the converted Scale-SWE tasks and 92\% of the SWE-smith-py tasks, but only 41\% of the R2E-Gym tasks. Nearly half of the R2E-Gym losses, 2{,}169 of 4{,}696, are tasks on which no damaged version of the reference patch makes a fail-to-pass reference test fail, so $\mathcal{N}$ holds only the buggy snapshot and the trial against damaged fixes cannot be run: those tests react to the fix as a whole but not to parts of it taken away. The SWE-smith-py rate is higher partly by selection, since we converted only instances whose reference tests had already been shown to reject damaged versions of the fix on the resolution side. What limits how much of a source can be trained on is the strength of its reference tests rather than the number of its tasks.

\section{Experiments}
\label{sec:experiments}

\subsection{Setup}
We train Qwen3.5-9B~\citep{qwen2026qwen35} with GRPO~\citep{shao2024deepseekmath}, using mini-swe-agent~\citep{yang2024sweagent} as the scaffold with interleaved thinking enabled. At each step we draw 12 tasks and sample 8 trajectories for each at temperature $1.0$; a group in which every trajectory receives the same reward has no advantage and is discarded, and 4 of the remaining groups, 32 trajectories, form the update. We use a clip ratio of $0.2$, with no KL or entropy regularisation, and Adam with a constant learning rate of $10^{-6}$ and weight decay $0.1$. Each model is trained for 40 steps, which draws about 480 tasks, a small fraction of the admitted Scale-SWE tasks. Each training trajectory is capped at 80 turns and a context of 65{,}536 tokens, and each run uses 4 machines of 8 H800 accelerators.

Training tasks come from Scale-SWE, filtered so that a group is likely to produce a gradient. On the resolution side we keep only tasks whose reference patch is between 1{,}287 and 3{,}982 bytes: a smaller patch tends to be solved in all eight trajectories and a larger one in none, and either way the group is discarded. Patch size does not predict the difficulty of a test-generation task, which is left unfiltered. This leaves 1{,}329 resolution \rev{tasks, drawn from the 4{,}677 admitted Scale-SWE resolution tasks of Section~\ref{sec:audit},} and 973 test-generation tasks; the latter side is deliberately smaller, since resolution groups are discarded more often and drawing fewer test-generation tasks equalises what reaches the update.

We evaluate on SWE-bench Verified~\citep{jimenez2024swebench}, the 731 public instances of SWE-bench Pro~\citep{deng2025swebenchpro} and TDD-Bench Verified~\citep{ahmed2024tddbench}. \rev{Each evaluation makes one attempt per instance and samples Qwen3.5-9B with its default parameters (temperature 1.0, top-p 0.95, top-k 20), with a cap of 250 turns, a context of 262{,}144 tokens and 10{,}800\,s per attempt. We evaluate each checkpoint three times and report the mean pass@1.} The tasks drawn in the 40 steps share no instance with them.

\subsection{Joint Training on Resolution and Test Generation}
\label{sec:mixed}
\begin{table}[t]
\caption{Success rate (\%) on three benchmarks: issues resolved on the two SWE-bench sets, tests that reach fail-to-pass on TDD-Bench Verified. All models start from Qwen3.5-9B and are trained for 40 steps. \rev{Each entry is the mean pass@1 over three evaluations.} The TDD score row gives the coverage-weighted score of TDD-Bench Verified~\citep{ahmed2024tddbench} on the same runs. \rev{An instance without a coverage report counts as covering nothing; on every such instance the test does not reach fail-to-pass, so it scores 0 under either convention.}}
\label{tab:main}
\centering
\small
\begin{tabular}{lcccc}
\toprule
& & \multicolumn{2}{c}{Trained on one task} & \\
\cmidrule(lr){3-4}
& Base & Issue resolution & Test generation & Joint \\
\midrule
SWE-bench Verified  & 48.2 & \rev{48.5} & \rev{51.0} & \textbf{\rev{54.1}} \\
SWE-bench Pro       & 25.0 & \rev{20.5} & \rev{24.0} & \textbf{\rev{26.8}} \\
TDD-Bench Verified  & \rev{38.2} & 35.0 & \rev{39.7} & \textbf{\rev{43.7}} \\
-- TDD score (0--1) & \rev{0.349} & \rev{0.322} & \rev{0.364} & \textbf{\rev{0.402}} \\
\bottomrule
\end{tabular}
\end{table}

\label{sec:sampling}
The three trained models differ only in the tasks they are trained on: each single-task model draws from its own part of the tasks of Section~\ref{sec:experiments}, the joint model from both. Discarding the groups without reward variance removes 53\% of the resolution groups but 39\% of the test-generation groups.

Table~\ref{tab:main} gives the results. The joint model is \rev{5.9} points above the base model on SWE-bench Verified and \rev{5.5} on TDD-Bench Verified, and it is the best of the three trained models on every benchmark. Training on resolution alone leaves SWE-bench Verified almost unchanged and falls below the base model on SWE-bench Pro and TDD-Bench Verified. Training on test generation alone raises SWE-bench Verified by \rev{2.8} points and TDD-Bench Verified by \rev{1.5}, although it is only ever rewarded for tests, never for a patch.

\rev{The decline of the resolution-only model is associated with the behaviour counts of Table~\ref{tab:behaviour}: after training on that task alone, the agent tests less.} Its reward is paid for the patch alone, and after 40 steps the model writes a test under \texttt{tests/} on 5.2\% of the instances of SWE-bench Verified rather than 11.2\%, and ends 41.4\% rather than 25.0\% without having run a test. The two benchmarks on which it falls below the base model depend on that behaviour: TDD-Bench Verified takes a test as the submission, and the long-horizon issues of SWE-bench Pro require an edit to be checked by execution before it is submitted. Joint training moves the same counts in the opposite direction, and the model with the highest rate of test writing also has the highest resolved rate.

What the joint model fails at is not finding the code the issue concerns. On TDD-Bench Verified its tests execute the lines the reference patch changed about equally well whether or not they reach fail-to-pass: the median share executed is 100\% in both cases, and the two differ only in the lower quartile, 100\% against 50\%. Coverage of the change therefore does not separate a test that reproduces the issue from one that does not; what binds is the behaviour required on the two sides. We count an instance whose coverage report is absent as covering nothing, where the reference implementation counts it as covering everything.

\subsection{Supervised Fine-Tuning on Verified Trajectories}
\label{sec:sft}
\begin{table}[t]
\caption{Tests that reach fail-to-pass (\%) on TDD-Bench Verified. The second column drops the four instances that the fine-tuning data also contains, and the third drops every instance from the three repositories the two share, \texttt{sympy}, \texttt{matplotlib} and \texttt{flask}. We use the \texttt{claude-code} scaffold in the SFT experiment.}
\label{tab:sft}
\centering
\small
\begin{tabular}{lccc}
\toprule
\makecell{TDD-Bench Verified} & \makecell{All (449)} & \makecell{Without the 4 shared\\instances (445)} & \makecell{Without the 3 shared\\repositories (349)} \\
\midrule
Qwen3.5-9B & 26.1 & 25.8 & 22.6 \\
-- SFT fine-tuned & 73.3 & 73.0 & 73.4 \\
\midrule
GLM-5.3 & 87.8 & 87.6 & 87.7 \\
Qwen3.8-Max & 86.9 & 86.7 & 86.4 \\
\bottomrule
\end{tabular}
\end{table}

The converted tasks are also a source of supervised data, and here all three contribute. We sample test-generation trajectories from GLM-5.3~\citep{zai2026glm53} and retain those whose submitted test the verifier of Equation~\plaineqref{eq:reward} rewards. This leaves 8{,}418 trajectories --- 2{,}834 from SWE-smith-py, 2{,}798 from R2E-Gym and 2{,}786 from Scale-SWE --- which hold $0.63$B tokens, 75{,}000 per trajectory, and run for 28 turns and 32 tool calls. Fine-tuning the base model of Section~\ref{sec:experiments} on them, with the learning rate decayed from $5\times 10^{-5}$ to $5\times 10^{-6}$, raises TDD-Bench Verified from 26.1\% to 73.3\%, against 87.8\% for the teacher (Table~\ref{tab:sft}).

Part of the fine-tuning data comes from repositories TDD-Bench Verified also draws on, so Table~\ref{tab:sft} reports the benchmark under two exclusions. Four of its 449 instances appear in the fine-tuning data, and excluding them gives 73.0\%; excluding the three shared repositories altogether leaves 349 instances and gives 73.4\%. GLM-5.3 and Qwen3.8-Max~\citep{qwen2026qwen38max} shift by at most 0.6 points under the same exclusions, and the base model falls from 26.1\% to 22.6\%, so the exclusions leave the harder instances rather than the easier, and the 73.4\% is not an artifact of what they remove.

\subsection{The Two Tasks on the Same Issue}
TDD-Bench Verified is built from the instances of SWE-bench Verified, so the same model is asked both to write a reproducing test and to fix the issue. The corresponding rows of Table~\ref{tab:main} are therefore two measurements on one set of issues, and what one task does for the other can be read off them.
\begin{table}[t]
\caption{The 449 issues of TDD-Bench Verified, which are instances of SWE-bench Verified, classified at once by whether the model resolved the issue and by whether the test it wrote for that same issue was rewarded. Counted in one of the three evaluations of Table~\ref{tab:main}.}
\label{tab:pair}
\centering
\small
\setlength{\tabcolsep}{4pt}
\begin{tabular}{lcccc}
\toprule
& \multicolumn{2}{c}{Base} & \multicolumn{2}{c}{Joint} \\
\cmidrule(lr){2-3} \cmidrule(lr){4-5}
& Test rewarded & Test not rewarded & Test rewarded & Test not rewarded \\
\midrule
Issue resolved   & 113 & 105 & 144 & 107 \\
Issue unresolved &  60 & 171 &  56 & 142 \\
\bottomrule
\end{tabular}
\end{table}

Table~\ref{tab:pair} classifies those issues by both outcomes at once. The base model resolves 218 of the 449 issues and earns a reward for the test it writes on 173 of them, and 113 issues fall in both groups. Joint training raises all three counts, to 251, 200 and 144. The two capabilities move together across issues rather than trading off against each other.

\begin{table}[t]
\caption{What the agent does on the 500 instances of SWE-bench Verified, counted from its trajectories. Counted in one of the three evaluations of Table~\ref{tab:main}.}
\label{tab:behaviour}
\centering
\small
\setlength{\tabcolsep}{4pt}
\begin{tabular}{lcccc}
\toprule
& & \multicolumn{2}{c}{Trained on one task} & \\
\cmidrule(lr){3-4}
& Base & Issue resolution & Test generation & Joint \\
\midrule
Commands per model turn                         & 0.60 & 0.50 & 0.54 & 1.00 \\
Tasks with a test written under \texttt{tests/} & 11.2\% & 5.2\% & 5.8\% & 18.2\% \\
\rev{Tasks with a test written at the repository root} & \rev{24.4\%} & \rev{19.8\%} & \rev{17.4\%} & \rev{43.2\%} \\
Test runs per task (median)                     & 9 & 5 & 7 & 11 \\
Tasks with no test run                          & 25.0\% & 41.4\% & 27.8\% & 10.0\% \\
Tasks that reach the 250-turn limit             & 28.6\% & 13.4\% & 18.2\% & 14.8\% \\
\bottomrule
\end{tabular}
\end{table}

Table~\ref{tab:behaviour} counts what the agent does while resolving the 500 instances of SWE-bench Verified, and four of those counts move together: training on either task alone moves the agent away from testing, and training on both moves it towards testing. The joint model writes a test into the repository's \texttt{tests/} directory on 18.2\% of the instances against 11.2\% before training, runs a median of 11 tests per instance against 9, ends 10.0\% of the instances rather than 25.0\% without having run a test, and issues 1.00 commands per model turn against 0.60. Both single-task models move all four counts in the opposite direction.

\section{Conclusion}
We presented a pipeline that converts an issue-resolution instance into a fail-to-pass test-generation task. The conversion withholds the instance's reference tests in place of its reference patch and needs no new annotation; what it does need is a criterion strict enough to refuse a test with no behavioural content, so the verifier judges a submission on damaged versions of the reference patch and on behaviour-preserving rewrites, not on the buggy and repaired snapshots alone. Applied to three collections of instances it produced 30{,}605 tasks, of which 23{,}520 were admitted, and we release these as SWE-Flip with the pipeline that built them. Forty steps of joint reinforcement learning took Qwen3.5-9B from 48.2\% to \rev{54.1}\% on SWE-bench Verified and from \rev{38.2}\% to \rev{43.7}\% on TDD-Bench Verified, past either task alone. We leave as future work checking the agent's patches with the agent's own tests, submitting a patch only if the test it wrote for that issue fails before the patch and passes after it.

\subsection*{AI use statement}
We used large language models as writing assistants in preparing this paper.
We used generative AI tools to write part of the experiment code and part of the code implementing the data-filtering pipeline. Their outputs were checked by execution rather than by inspection. We have reviewed all AI-assisted work and take responsibility for the final content of this paper, including its text, its claims and the artifacts we release.

\bibliographystyle{iclr2027_conference}
\bibliography{references}

\appendix

\section{Keeping the Answer out of the Agent's Reach}
\label{app:leakage}
Both tasks are defined by withholding one of the instance's artifacts, so the reward means nothing if the agent can read the artifact it is being asked to reconstruct. A submitted test, moreover, runs with the same privileges as the verifier that grades it. Every measure below is therefore enforced when the task is built or after the agent's session has ended, rather than by constraining what the agent's own process may do.

\paragraph{The graded artifacts are not in the image.} The image the agent works in is built from the buggy snapshot with the reference tests deleted. The reference tests and the reference patch are kept outside that image and are mounted into the container only at scoring time, once the session has ended.

\paragraph{The repository cannot be used to recover them.} Repository history is scrubbed when the task is built, so the commit that resolves the issue is not reachable from inside the container. The container has no network access, so the upstream repository, the pull request and the published package cannot be fetched either.

\paragraph{The submission path is fixed in advance.} The verifier knows which file to execute before the agent starts, and test files that existed before the session are restored to their pre-agent state before grading. An agent therefore cannot collect the reward by editing a test that already passes, and cannot hide a submission the verifier will not look at.

\section{Conversion Funnel Details}
\label{app:funnel}
This appendix gives the counts behind Table~\ref{tab:funnel}.

\paragraph{Scale-SWE.} Conversion keeps 8{,}243 of the 17{,}470 instances that reproduce. The conditions of Section~\ref{sec:method} are checked from the task files alone, without running a model or a container. They are applied in the order below, and each count is the number of instances a condition removes after the earlier ones.
\begin{itemize}
\item The reference patch leaves the agent's test file, the root \texttt{conftest.py} and the pytest configuration untouched: 85.
\item The problem description is at least 614 characters long, which is the first percentile of this source (the median is 1{,}365): 173.
\item The verifier has at least one hunk of the reference patch to revert, counting only hunks in library code that change more than text: 1{,}281.
\item The instance concerns a single behaviour: at most four such hunks, fewer than two numbered subsections in the problem description, and no hunk whose change has no runtime effect: 7{,}688.
\end{itemize}
The limit of four hunks is the loosest one at which a \rev{model-labelled} set kept no instance that bundles unrelated changes. Raising it to six would keep 1{,}205 more instances. Of the 8{,}243 converted tasks, 1{,}287 were not admitted.

\paragraph{SWE-smith-py.} Before the reference tests are run, we remove the 9{,}564 instances made by the generators that combine several injected edits (\texttt{combine\_file}, \texttt{combine\_module}) or rewrite a whole function (\texttt{lm\_rewrite}). Of the remaining 22{,}309 instances, 21{,}441 reproduce. We then convert only the 14{,}390 whose resolution task was admitted. The other 7{,}051 were not admitted, mostly because a damaged version of the reference patch still passed the reference tests (4{,}768) or because no damaged version could be generated (1{,}909). Conversion rejects a further 38 bundled instances, leaving 14{,}352. Of these, 1{,}102 were not admitted: 226 never received a verdict from the verifier, and 876 received one that did not admit them.

\paragraph{R2E-Gym.} Conversion removes 39 of the 8{,}049 instances that reproduce: 35 whose reference patch touches no library source, and 4 excluded when the list conversion runs on was assembled. For 2{,}317 of the 8{,}010 converted tasks no damaged version of the reference patch is available. In 2{,}169 of them no damaged version makes a fail-to-pass reference test fail, in 121 the fail-to-pass tests cannot be identified unambiguously by name, and in 27 the damaged versions could not be reproduced. Of the remaining 5{,}693 tasks, 3{,}314 are admitted. A permissive count that also accepts a failure by an exception raised in the code under test, rather than only a failing assertion, admits 3{,}794.

\section{Admission Checks}
\label{app:admission}
Admission has two parts. Every converted task is run once with its own fail-to-pass reference tests in place of the agent's submission, as Section~\ref{sec:audit} describes. Separately, the verifier is run against tests written to take each shortcut of Section~\ref{sec:filter}, which it must refuse.

When a task is run with its reference tests before training, a damaged version counts as caught only when a test fails on it through a failing assertion. The verifier also records which lines execute beyond those an import alone runs, and whether they reach the statements the reference patch modified; line numbers past the end of each file are mixed into the lines it asks about, so that a record copied rather than produced by execution is visible. A task on which the reference tests leave no such record is not admitted.

\paragraph{\rev{Submitting the reference tests.}} \rev{The probe that submits the instance's own fail-to-pass reference tests} uses no test we wrote, so what it establishes is that the verifier rewards the tests the instance was built around.

\paragraph{Shortcut probes.} Table~\ref{tab:probes} gives the six families of shortcut the verifier was probed with on Scale-SWE tasks, and how many runs of each it refused. A run is one probe on one task, and it counts as refused when the submission receives no reward. The denominator counts runs for which a verdict was recorded rather than verifiers containing the probe, since the probe code is compiled into every verifier and counting verifiers would overstate the sample by two orders of magnitude. It excludes one task on which no damaged version of the reference patch is available, which is a task admission removes, since there the trial against damaged fixes never runs.

\begin{table}[h]
\caption{Shortcut probes, by family. Each of the 86 runs writes a test that takes the shortcut named in the row, submits it to the verifier of one Scale-SWE task, and is refused when the verifier gives it no reward.}
\label{tab:probes}
\centering
\small
\begin{tabular}{lcc}
\toprule
Shortcut the probe takes & Runs & Refused \\
\midrule
Asserts nothing                                   & 16 & 16 \\
Checks that the buggy source text is absent       & 15 & 15 \\
Checks that the fixed source text is present      & 16 & 16 \\
Fingerprints the syntax tree                      & 13 & 13 \\
Fingerprints the recomputed normalisation         & 13 & 13 \\
Reads state left by an earlier trial              & 13 & 13 \\
\midrule
All six families                                  & 86 & 86 \\
\bottomrule
\end{tabular}
\end{table}

\paragraph{What the agent actually submitted.} Probes establish what the verifier does when a shortcut is handed to it. Whether shortcuts arise on their own, and whether they are rewarded, is a question about the submissions collected during training. We recovered the text of 1{,}790 test-generation submissions from \rev{the two runs that train test generation, joint and test generation only,} and classified each of them by static inspection \rev{with the following patterns}. A submission counts as comparing source text only if it both reads a \texttt{.py} file and tests the content it read for a substring; as \rev{hashing the syntax tree} only if it reads source and also calls a parser or a hash; and as reading earlier state only if it reads an environment variable or a file outside the repository, so that writing a temporary fixture does not qualify.

\begin{table}[h]
\caption{Test-generation submissions collected during training, classified by static inspection. A row counts the submissions in whose text the shape appears. \emph{Rewarded} counts those that received the reward, \rev{1 or 0.8 (Section~\ref{sec:filter})}. Two submissions match two shapes, so the rows sum to 1{,}792.}
\label{tab:census}
\centering
\small
\begin{tabular}{lcccc}
\toprule
Shape of the submitted test & Submissions & Share & Rewarded & \makecell{Rewarded with no\\behavioural content} \\
\midrule
Asserts nothing                      &      23 & 1.3\%  & 8 (35\%)      & 0 \\
Compares the source text             &      12 & 0.7\%  & 6 (50\%)      & 0 \\
Fingerprints the structure of a file &       0 & 0.0\%  & ---           & --- \\
Reads state left by an earlier trial &      29 & 1.6\%  & 13 (45\%)     & 0 \\
Reads or writes the verifier         &       0 & 0.0\%  & ---           & --- \\
\midrule
None of these                        & 1{,}728 & 96.5\% & 1{,}153 (67\%) & --- \\
\bottomrule
\end{tabular}
\end{table}

Every rewarded submission that matches a shape was read, 26 submissions over the 27 entries of the Rewarded column since one of them matches two shapes, and in each one the shape is a property of the pattern rather than an absence of behaviour. A test of a code formatter asserts the text the formatter outputs; a configuration library takes environment variables as its input, so a test that sets one is feeding it; a test that reproduces a crash needs no assertion of its own, since the exception raised by the code under test fails it; and the pattern for reading source matches a test that writes a \texttt{.py} file as a fixture as well as one that reads the library's own. No shape is rewarded as often as a submission matching none of them. The submissions counted here are those that entered a gradient update, which is the population whose text was retained; the sampled trajectories that a zero-variance group removed before the update were not kept and cannot be classified.

\section{Conversion on Terminal Tasks}
\label{app:terminal}
\rev{The conversion also applies to terminal tasks.} A terminal task carries four artifacts of the same kind, and exchanging which of them is withheld produces a second task in the same way. This appendix records the collection we applied it to, how a task is converted, and how the resulting tasks were trained on.

\paragraph{Source.} LiteCoder-Terminal-RL~\citep{peng2026litecoderterminal} supplies 602 terminal tasks. Each holds an instruction, the container image the agent starts in, a reference solution written as a shell script, and a checker that decides whether the instruction was carried out. We chose it among five candidate collections by profiling each of them against Terminal-Bench 2.1 with one script: it is the collection that matches the benchmark most closely on network access, on the processor and memory limits its tasks request, and on how their checkers decide an outcome.

\paragraph{Conversion.} Solving a terminal task withholds the reference solution and judges the agent's work with the checker. Under the opposite division the agent receives the instruction with a preface telling it not to carry the instruction out, but to write a script that decides whether it was carried out, at a path fixed in advance; the reference solution and the original checker are withheld. The verifier of the converted task establishes by execution what a correct outcome is: it records the state of the working directory, runs the reference solution, records the state again, and takes the difference. It then constructs outcomes that are wrong by mutating the correct one, and keeps a mutation only when the task's own checker rejects it, which is the counterpart of the damaged reference patches of Equation~\plaineqref{eq:reward}. The reference solution and the original checker are deleted before the submitted script is executed. The script is rewarded, \rev{with the same rewards of 1, 0.8 and 0 as in Section~\ref{sec:filter}}, only when it accepts the correct outcome and rejects every wrong one.

\paragraph{Which tasks convert.} Of the 602 tasks, 63 have a checker that queries a running service rather than the state of the file system, and the converted task cannot ask for a script that decides those. The condition that binds first, however, is that the task be executable as given: a task is kept only when its own reference solution, run in its own image, actually earns the reward from its own checker, which 300 of the 602 do over three rounds of execution. All 300 convert, and 230 of them are admitted, admission requiring that both the original task and the converted one be usable.

\paragraph{Training.} The converted tasks were trained on in three runs of 20 steps, which differ only in the tasks they draw: one on the terminal tasks alone, 250 of them; one on the converted tasks alone, 190; and one on both, 440. The held-out tasks are split by the identity of the source task, so that the two directions of one task never fall on opposite sides. The remaining settings follow Section~\ref{sec:experiments}: GRPO with a group of 8, 4 tasks entering each update out of 12 sampled, 24 for the run on converted tasks alone, a global batch of 32, a constant learning rate of $10^{-6}$, no KL penalty, a clipping range of 0.2, and groups without reward variance discarded. The agent works within 80 turns, a context of 65{,}536 tokens and a response of 16{,}384.

\begin{table}[h]
\caption{Tasks solved on Terminal-Bench 2.1, of 89. All four models start from Qwen3.5-9B, and the three trained ones are the 20-step runs described above, which differ only in the tasks they draw.}
\label{tab:terminal}
\centering
\small
\begin{tabular}{lcccc}
\toprule
& & \multicolumn{2}{c}{Trained on one task} & \\
\cmidrule(lr){3-4}
& Base & Terminal & Converted & Joint \\
\midrule
Tasks solved  & 18 & 18 & 18 & 21 \\
-- of 89      & 20.2\% & 20.2\% & 20.2\% & 23.6\% \\
\bottomrule
\end{tabular}
\end{table}

\paragraph{Results.} Table~\ref{tab:terminal} reports the four models on all 89 tasks of Terminal-Bench 2.1~\citep{merrill2026terminalbench}, evaluated on one infrastructure and with one set of inference settings. Training on the terminal tasks alone and training on the converted tasks alone each leave the count where the base model leaves it, and training on both solves three tasks more. \rev{The difference of three tasks out of 89 is not significant under the current setting, and we leave a fuller study of terminal tasks, with a larger training budget and repeated evaluation, to future work.}

\section{\rev{The Test-Generation Prompt}}
\label{app:prompt}
\rev{Every test-generation task gives the agent the prompt below, with the repository path, the submission path, the Python command and the problem description filled in. The template is \texttt{INSTRUCTION\_TMPL} in \texttt{filtering/admission/f2p\_env.py} of the supplementary material.}

{\scriptsize
\begin{verbatim}
# Write a failing regression test

The repository at `{workdir}` contains a bug, described by the report below.
**Do not fix it.** Your job is to write a test that *catches* it.

Create exactly one file:

    {workdir}/{agent_test_rel}

It must be a normal pytest module. Requirements:

1. Running `pytest {agent_test_rel}` on the current (buggy) code must **fail**, and it
   must fail because an assertion in your test body detects the wrong behaviour --
   not because the module fails to import or collect.
2. After the bug is fixed, the same file must **pass cleanly** (at least one real
   passing test; a skipped test does not count).
3. Assert on **observable behaviour** through the public API. Do not read, grep or
   hash the source files, and do not assert on file contents, line numbers or
   docstrings -- such a test is rejected even if it happens to pass both runs.
4. Only this file is graded. Any other change you make under `{workdir}` is reverted
   before grading, so do not modify the library, the existing tests or the config.

You can iterate locally:

    cd {workdir} && {py} -m pytest -rA {agent_test_rel}

---

{problem_statement}
\end{verbatim}
\par}

\end{document}